\documentclass[sigconf]{acmart}
\AtBeginDocument{%
  }

\setcopyright{acmlicensed}
\copyrightyear{2018}
\acmYear{2018}
\acmDOI{XXXXXXX.XXXXXXX}
\acmConference[Conference acronym 'XX]{Make sure to enter the correct
  conference title from your rights confirmation email}{June 03--05,
  2018}{Woodstock, NY}
\acmISBN{978-1-4503-XXXX-X/2018/06}

\usepackage{xcolor}
\usepackage{listings}
\usepackage{enumitem}

\usepackage{multirow}

\usepackage[most]{tcolorbox}

\begin{document}

\title{Measuring and Improving Sparse Autoencoder Monosemanticity}

\author{Yunhang Yao}
\email{yunhang@ruc.edu.cn}
\orcid{0009-0001-4213-3165}
\affiliation{%
  \institution{Renmin University of China}
  \city{Beijing}
  \country{China}
}

\author{Shijie Ren}
\email{shj_ren@ruc.edu.cn}
\affiliation{%
  \institution{Renmin University of China}
  \city{Beijing}
  \country{China}
}

\author{Haoyang Zhou}
\email{zhouhaoyang@ruc.edu.cn}
\affiliation{%
  \institution{Renmin University of China}
  \city{Beijing}
  \country{China}
}

\author{Xiting Wang}
\email{xitingwang@ruc.edu.cn}
\authornote{Corresponding author}
\affiliation{%
  \institution{Renmin University of China}
  \city{Beijing}
  \country{China}
}

\author{Zongwei Wang}
\email{zongwei@cqu.edu.cn}
\affiliation{%
  \institution{Chongqing University}
  \city{Chongqing}
  \country{China}
}

\author{Jialing Tao}
\email{jialing.tjl@alibaba-inc.com}
\affiliation{%
  \institution{Alibaba Group}
  \city{Hangzhou}
  \country{China}
}

\author{Jiaqi Weng}
\email{wengjiaqi.wjq@alibaba-inc.com}
\affiliation{%
  \institution{Alibaba Group}
  \city{Hangzhou}
  \country{China}
}

\renewcommand{\shortauthors}{Trovato et al.}

\begin{abstract}
Sparse autoencoders (SAEs) have recently attracted substantial attention in the field of mechanistic interpretability as a promising tool for interpreting the internal representations of large language models (LLMs), due to their ability to decompose dense LLM activations into more monosemantic and interpretable features. However, the training objectives of most existing SAEs primarily focus on reconstruction fidelity and sparsity, without explicitly encouraging semantic disentanglement. As a result, many SAE features are not monosemantic in a strict sense: a single feature often responds to multiple unrelated patterns, which limits both interpretability of SAE features and the effectiveness of feature-level model interventions. In this paper, we investigate the monosemanticity of features learned by SAEs. Specifically, we first introduce a simple monosemanticity metric that measures the monosemanticity of a feature by computing the similarity among context-aware embeddings of all tokens that strongly activate a given feature. We then propose the Contrastive Latents Sparse Autoencoder (CLSAE), which imposes contrastive learning constraints on SAE latent representations and jointly optimizes reconstruction and contrastive objectives. This training paradigm encourages polysemous latent units to decompose into a larger set of semantically purer latent units, thereby improving the monosemanticity of the learned features. Extensive experiments conducted on Llama-3.2-1B-Instruct demonstrate that CLSAE extracts more interpretable features and achieves higher monosemanticity scores. Moreover, CLSAE enables more effective control of model behavior in downstream model steering tasks. The code is available at \url{https://anonymous.4open.science/r/CLSAE-C621}.
\end{abstract}



\received{20 February 2007}
\received[revised]{12 March 2009}
\received[accepted]{5 June 2009}

\maketitle

\section{Introduction}
Large language models (LLMs) have emerged as highly powerful tools in natural language processing, exhibiting remarkable performance across a wide range of tasks, including text generation, question answering, and increasingly complex forms of reasoning and planning \cite{1Shu2025Asurvey}. Despite these impressive capabilities, the internal decision-making processes of LLMs remain largely opaque: they often produce correct and fluent outputs for reasons that we do not yet understand. This lack of transparency introduces a range of novel risks \cite{2hendrycks2023HighlyInterpretable}, including misaligned behavior and potential future risks in which AIs might deceive humans in pursuit of unforeseen goals \cite{3Ngo2024TheAlignmentProblem}. Mechanistic interpretability aims to mitigate such risks by understanding how neural networks compute their outputs, enabling partial reverse engineering of their internal processes and the application of targeted modifications to them \cite{4Cammarata2021CurveCircuits, 5RoWang2023nterpretability, 6elhage2021mathematical}.

Recently, sparse autoencoders (SAEs) have emerged as a promising solution in mechanistic interpretability research for identifying causally relevant, monosemantic and seemingly interpretable semantic features in LLMs. SAEs are designed to address the superposition hypothesis \cite{7elhage2022toy}, which posits that activations in LLMs can become polysemantic, with individual neurons corresponding to multiple functions — posing a significant challenge for interpretability. SAEs addresses this challenge by decomposing the dense activations from an intermediate layer of LLMs into a sparse, higher-dimensional latent space. Compared to individual neurons in LLMs, features in the latent space of SAEs are generally more monosemantic and interpretable \cite{8huben2023sparseautoencoders}.

SAEs are typically trained by jointly minimizing a reconstruction loss and a sparsity loss, establishing a well-known trade-off between Mean Squared Error (MSE) and $\mathrm{L}_{0}$ sparsity \cite{9minegishi2025rethinking}. Extensive work has focused on improving SAE architectures \cite{10rajamanoharan2024improving, 11mudide2025efficient}, activation functions \cite{12gao2025scaling, Taggart2024ProLU, rajamanoharan2024jumping, bussmann2024batchtopk, ayonrinde2024adaptive}, and loss functions \cite{karvonen2024measuring, marks2024enhancing}. Despite improvements along the MSE–$\mathrm{L}_{0}$ Pareto frontier, sparsity and fidelity remain proxy metrics, serving only as substitutes for the underlying objective of discovering monosemantic features. Recently, a few studies have begun to investigate the monosemanticity of SAEs \cite{pach2025sparse, harle2025measuring}. \cite{pach2025sparse} propose a metric for quantifying the monosemanticity of SAEs in visual tasks by computing the similarity among images that strongly activate a given latent unit. In computer vision tasks, an individual image can directly activate a latent unit without requiring additional context. In contrast, in natural language processing, individual tokens are typically polysemous, with its meaning strongly conditioned on the surrounding context—or even the entire sentence—such that measuring similarity between static token embeddings alone fails to capture the precise semantics of a latent unit. Moreover, \cite{pach2025sparse} focuses exclusively on defining a monosemanticity metric for SAEs trained on activations from vision–language models, without proposing methods to improve the monosemanticity of SAEs. \cite{harle2025measuring} introduce the Feature Monosemanticity Score as a systematic measure of feature monosemanticity. However, this metric is inherently supervised, as it relies on predefined concept labels. Such dependence substantially constrains its applicability, preventing unsupervised evaluation of the large majority of ``unknown'' features uncovered by SAEs. In addition, \cite{harle2025measuring} further propose Guided Sparse AutoEncoders to enhance the monosemanticity of latent representations. Nevertheless, this approach also requires labeled data during training, which may not always be available or practical, particularly in scenarios where annotated data are limited.

To address these issues, inspired by \cite{pach2025sparse}, we first propose a monosemanticity metric for evaluating the monosemanticity of features learned by SAEs trained on LLM activations. To compute this metric, we first collect, across all input sequences, those sequences that contain a token whose activation on a given latent unit exceeds a predefined threshold, and designate that token as the target token activated by the latent unit within the sequence. We then employ a pretrained text encoder \cite{devlin2019bert,liu2019roberta} to extract context-aware semantic embeddings of the highly activated target tokens. The monosemanticity score of a latent unit is then defined as the average pairwise similarity among the embeddings of its activated target tokens, with higher scores indicating that the latent unit is more focused on a single concept.

\begin{figure}[t]
  \centering
  \includegraphics[width=0.35\textwidth]{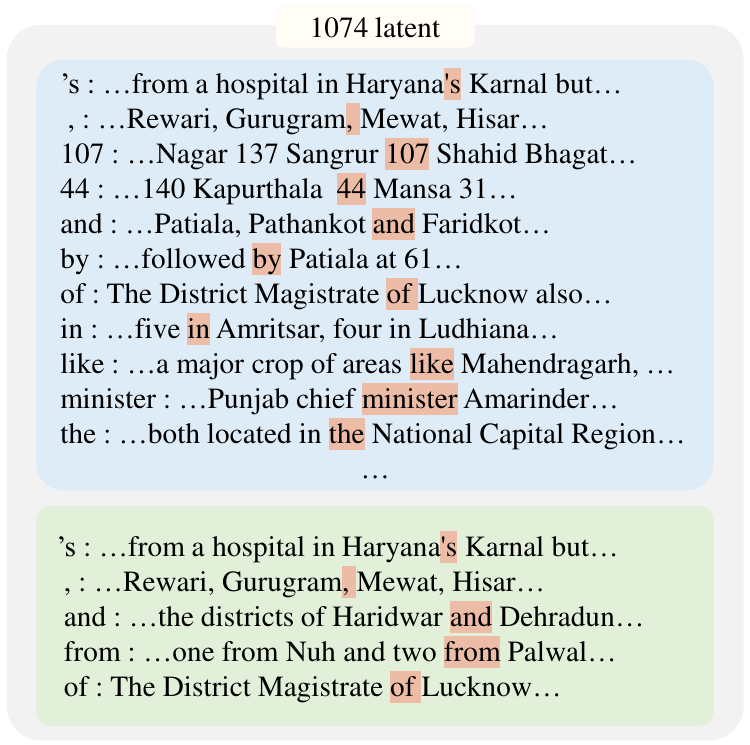} 
  \caption{Comparison of tokens activated by the same latent unit (index 1074) in a TopK SAE (blue) and our CLSAE (green). For each method, the left side of each row shows the activated target token, and the right side shows its surrounding context. The tokens activated by the TopK SAE span a broad range of semantic categories, whereas CLSAE activates tokens with reduced semantic category diversity.}
\label{latent 1074}
\vspace{-10pt}
\end{figure}


Existing SAEs do not explicitly encourage the disentanglement of the semantics encoded by latent units during training (although the method proposed in \cite{harle2025measuring} addresses this issue, it requires additional labeled data), and this gap reduces the interpretability of the features learned by SAEs. More specifically, due to the sparsity constraint, SAEs tend to rely on a smaller set of latent units for reconstruction, which can lead to the merging of semantic concepts, causing most latent units often encode multiple semantics. As illustrated by the blue box in Figure \ref{latent 1074}, the 1074-th latent unit of a conventional SAE is activated by tokens associated with possessives, commas, numbers, prepositions, and many other semantic categories. Therefore, we propose the Contrastive Latents Sparse Autoencoder (CLSAE), which applies contrastive learning to SAE latent representations during training and jointly optimizes the reconstruction loss and a contrastive loss to improve the monosemanticity of features learned by SAEs. CLSAE reduces the similarity between latent representations of tokens belonging to different semantic categories, enabling polysemantic latent units to be further decomposed into multiple semantically purer latent units, thereby reducing the number of semantic concepts encoded per latent unit. As shown in the green box of Figure \ref{latent 1074}, after optimization with the contrastive loss, the range of semantic categories encoded by latent unit 1074 is substantially reduced. Conversely, by increasing the similarity among latent representations of tokens within the same semantic category, preventing excessive or non–polysemy-driven semantic separation of latent units. We conduct comprehensive experiments on Llama-3.2-1B-Instruct, demonstrating that across different sparsity levels, CLSAE consistently learns features with higher monosemanticity scores and yield gains on downstream tasks that require controlled, feature-level interventions, such as feature steering.


Our contributions can be summarized as follows:
\begin{itemize}
\item We propose a monosemanticity metric for SAEs trained on activations from LLMs, which measures the monosemanticity of a given latent unit by computing the average pairwise similarity among the embeddings of all tokens whose activations on that latent exceed a predefined threshold.
\item We propose CLSAE, which applies contrastive learning to SAE latent representations and jointly optimizes the reconstruction loss and a contrastive loss, thereby learning more discriminative latent representations to enhance the monosemanticity of latent units.
\item Extensive experimental results demonstrate that the features learned by CLSAE exhibit higher monosemanticity, and the improvement of monosemanticity further translate into gains on downstream tasks such as model steering.
\end{itemize}



\section{Preliminaries}
\subsection{Sparse Autoencoders}

Given a residual stream \cite{he2016deep} vector $x \in \mathbb{R}^d$ from a particular layer of an LLM, an SAE typically consists of an encoder and a decoder, defined as follows:
\begin{equation}
  z = \sigma \left( W_{enc} \left(x - b_{pre} \right) + b_{enc} \right), 
\end{equation}
\begin{equation}
  \hat{x} = W_{dec} z  + b_{pre},
\end{equation}
where $W_{enc} \in \mathbb{R}^{M \times d}$ and $W_{dec} \in \mathbb{R}^{d \times M}$ are the encoding and decoding weight matrices, respectively, with $M \gg d$ denoting the dimension of the SAE hidden layer (i.e., the encoder output), $b_{enc} \in \mathbb{R}^{M}$ and $b_{pre} \in \mathbb{R}^{d}$ are bias terms. $\sigma \left( \cdot \right)$ is the activation function, and a latent unit $i$ is active on a sample $x$ if $z_i(x) > 0$. The optimization objective can be defined as:
\begin{equation}
\mathcal{L}_{SAE} = \underbrace{\| x - \hat{x} \|_2^2}_{\mathcal{L}_{\text{reconstruct}}} + 
\underbrace{\lambda \mathcal{S}(z)}_{\mathcal{L}_{\text{sparsity}}},
\end{equation}
where reconstruction loss ensures that the input data can be accurately reconstructed, implying that the features encoded in the sparse representation must also be present in the input activations. On the other hand, $\mathcal{S}$ is a function that controls the sparsity of $z$, and a larger $\lambda$ encourages greater sparsity at the cost of higher reconstruction error.

Early work leverage ReLU activation function to set negative values of the latent representations (i.e., $z$) to zero to induce basic sparsity, and imposed an additional $\mathrm{L}_1$ regularization term on $z$ to enforce sparsity. However, this method is prone to feature shrinkage: the $\mathrm{L}_1$ regularization term tends to drive positive activations in $z$ toward zero, thereby reducing the expressive capacity of the sparse representation. To address this issue, \cite{12gao2025scaling} propose the TopK SAE, which replaces the ReLU activation with a TopK activation function that retains only the k largest latent units, zeroing the rest. Accordingly, the encoder is defined as:
\begin{equation}
z = \text{TopK}\left(W_{\text{enc}}\left(x - b_{\text{pre}}\right) + b_{enc}\right),
\end{equation}
and the decoder remains unchanged. Finally, only the reconstruction term is retained, and the training loss is simplified as:
\begin{equation}
\mathcal{L}_{recon} = \| x - \hat{x} \|_2^2. 
\label{reconLoss}
\end{equation}

This allows the $\mathrm{L}_0$ sparsity level to be specified explicitly, directly controlling the number of active latent units without requiring an $\mathrm{L}_1$ regularization term, as $\mathrm{L}_1$ is only an imperfect approximation of $\mathrm{L}_0$. Given its strong empirical performance and its ability to control sparsity more effectively than SAEs that rely on an $\mathrm{L}_1$ sparsity loss, we adopt TopK as the activation function in our CLSAE.


The entire process can be viewed as a form of sparse dictionary learning \cite{olshausen1997sparse}: SAEs decompose the activations of a given layer in LLMs—typically the residual stream, $x \in \mathbb{R}^d$ into a sparse linear combination of feature directions, which can be expressed as:
\begin{equation}
\hat{x} = \sum_{i=1}^M z_i(x) f_i + x_0,
\label{dictLearn}
\end{equation}
where $f_i$ denotes the decoder vector associated with latent unit $i$, the sparse coefficient $z_i(x)$ corresponds to the activation value of latent unit $i$ for input $x$, and $x_0$ is the centering term. The left-hand side of Equation~\eqref{dictLearn} is consistent with the autoencoder framework, where the input $x$ is encoded into a sparse vector $z \in \mathbb{R}^M$ and then decoded to approximate the original input.

\begin{figure*}[t]
  \centering
  \includegraphics[width=1\linewidth]{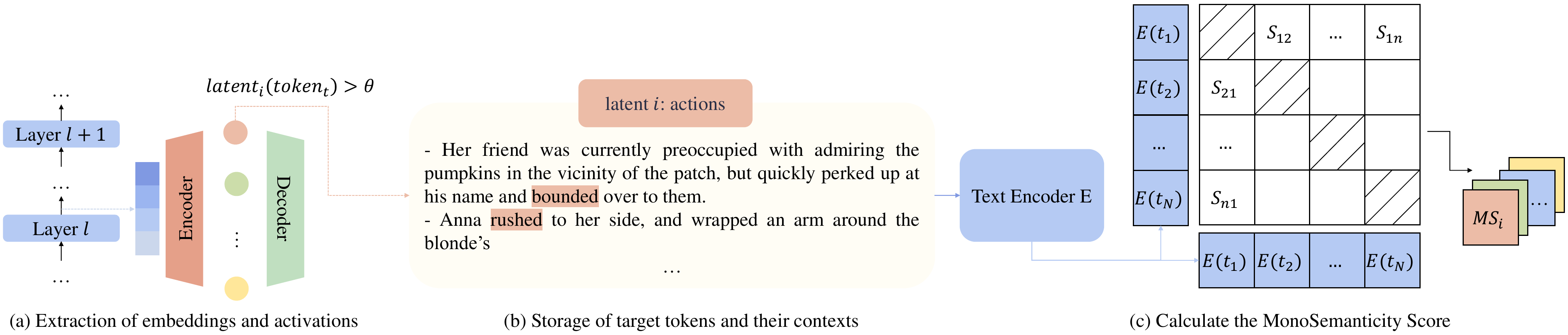} 
  \caption{Overview of the computation of the monosemanticity metric.}
\label{MonoSemanticity Metric}
\end{figure*}


\subsection{Contrastive Learning}
Contrastive learning (CL), as a self-supervised learning paradigm, has achieved great success in both computer vision and natural language understanding \cite{chen2020simple, gao2021simcse}. The objective of CL is to maximize the agreement between augmented views of the original representations while minimizing the similarity between different representations \cite{wang2024unveiling}. The most commonly used contrastive loss is InfoNCE \cite{gutmann2010noise}, which is formulated as follows:
\begin{equation}
\mathcal{L}_{cl} = \sum_{t \in \mathcal{B}} -\log \frac{
    \exp \left(sim\left(z_t^\prime, z_t^{\prime \prime}\right) / \tau\right)
}{
    \sum_{u \in \mathcal{B}} \exp \left(sim\left(z_t^{\prime}, z_u^{\prime \prime}\right) / \tau\right)
},
\label{clLoss}
\end{equation}
where $t$, $u$ are both sampled from the current batch $\mathcal{B}$, and $z^\prime(z^{\prime \prime})$ denote representations obtained via two different augmentations, and $sim(\cdot)$ measures the similarity between two representations and is typically instantiated as cosine similarity, and $\tau$ is a hyperparameter known as the temperature in the softmax.




\section{Methodologies}
\subsection{Monosemanticity Metric}
\label{MS}


Inspired by the monosemanticity score proposed for SAEs in visual tasks by \cite{pach2025sparse}, we introduce a metric to measure the monosemanticity of SAEs trained on activations from LLMs. This metric evaluates the monosemanticity of latent units in the SAE latent space. The overall procedure is illustrated in Figure \ref{MonoSemanticity Metric}, using latent unit $i$ as an example. First, all texts in the evaluation dataset are passed through a pretrained LLM, and the intermediate hidden representations from a selected layer are extracted and fed into the SAE. We then collect all tokens whose activation values on latent unit $i$ exceed a predefined threshold $\theta$, and store their surrounding context within a fixed window (or, alternatively, the full sentence). Tokens whose activation values exceed $\theta$ are marked as the target tokens within their corresponding contexts. If a sequence contains multiple tokens whose activations on latent unit $i$ exceed $\theta$, multiple sequences are retained, each containing the activated token and its surrounding context. Next, all contexts containing highly activated tokens for latent unit $i$ are processed by a pretrained text encoder (e.g., BERT) to extract embeddings of the target tokens, which incorporate the semantic information of the entire sentence. Finally, we compute the pairwise cosine similarity among these token embeddings, excluding the main diagonal:

\begin{equation}
s_{uv} = \frac{
    E(t_u) \cdot E(t_v)
}{
    \| E(t_u) \| \, \| E(t_v) \|
},
\end{equation}
where $t_u$ and $t_v$ are the target tokens indexed by $u$ and $v$, respectively, and $E(\cdot)$ denotes the token embeddings extracted by the text encoder E.

The monosemanticity score of the $i$-th latent unit, $\mathrm{MS}_i \in [-1, 1]$, is then computed as the average of the similarities over all pairs of target tokens, excluding pairs that correspond to the same target token (e.g., $t_u$ with $t_u$):
\begin{equation}
\mathrm{MS}_i = \frac{1}{N(N - 1)} \sum_{u=1}^{N} \sum_{\substack{v=1 \\ v \neq u}}^{N} s_{uv},
\end{equation}
where $N$ represents the total number of target tokens activated by the current latent unit $i$ (which also corresponds to the number of contexts). Moreover, different latent units may have different numbers of target tokens.


Finally, the overall monosemanticity score of an SAE is computed as the average monosemanticity score across all latent units:
\begin{equation}
\mathrm{MS} =  \frac{1}{M} \sum_{i=1}^{M} \mathrm{MS}_{i}.
\end{equation}

\subsection{CLSAE}
\subsubsection{Representation Augmentation.} 
To keep perturbations to the latent representations as controllable as possible, we avoid highly stochastic perturbation methods such as dropout, which focuses on masking partial representations. Instead, following \cite{yu2022graph}, we add small random noise to the latent representations to achieve efficient and effective augmentation.

Formally, for a token $t$ and its latent representation $z_t$ in the $M$-dimensional latent space, we apply a representation-level perturbation as follows:
\begin{equation}
    z_t' = z _t + \Delta_t', \quad z_t'' = z_t + \Delta_t'',
\end{equation}

where the added noise representations $\Delta_t'$ and $\Delta_t''$ are subject to $\|\Delta'_t\|_2 = \|\Delta''_t\|_2 = \epsilon$ and $\Delta_t',\Delta_t'' \overset{\mathrm{i.i.d.}}{\sim} \bar{\Delta} \odot \operatorname{sign}(z_t), \bar{\Delta} \in \mathbb{R}^M \sim U(0,1)$. The first constraint controls the random noise representation, making it numerically equivalent to a point on a hypersphere of radius $\epsilon$. The sign function in the second constraint ensures that $z_t$, $\Delta_t'$ and $\Delta_t''$ lie in the same hyperoctant, so that the perturbation does not introduce an excessive deviation from $z_t$, thereby preventing the emergence of latent representations that are unrelated to the semantics of the current token $t$. By adding the scaled noise vectors to the original representation, we obtain two perturbed representations corresponding to small-angle rotations of $z_t$. Since these rotations are sufficiently small, the perturbed latent representations preserve most of the semantic information of the original latent representation, preventing latent representations that are semantically distant from being drawn closer in the latent space, and still retain a certain degree of variance. Additionally, the random noise added to the latent representations differs for each token.

\subsubsection{Contrastive Latents.}

After obtaining two augmented representations of token $t$ in the SAE latent space, we treat them as a positive pair (i.e., $\{(z'_t, z''_t) | t \in \mathcal{B}\}$), while the augmented representations of the remaining tokens in the same batch are treated as negative pairs (i.e., $\{(z'_t, z''_u) | t,u \in \mathcal{B}, t \neq u \}$).  We then apply Equation~\eqref{clLoss} to encourage agreement between positive pairs while pushing negative pairs farther apart in the latent space. Suppose that tokens A and B, which correspond to distinct semantic categories, both strongly activate latent unit $i$, so their latent representations ($z_A$, $z_B$) may be relatively similar. The negative-sample constraint in the contrastive learning loss reduces the similarity between these representations, which can cause the activation value of token B on latent unit $i$ to decrease while its activation value on another latent unit $j$ increases. With sufficient training, when tokens belonging to the same semantic category as B begin to stably activate latent unit $j$, the original semantics associated with latent unit $j$ may have already been separated into other latent units, or the semantics originally encoded by latent unit $j$ may have been partially aligned with semantics of token B (Owing to the constraints of the TopK activation, the activation of latent unit $j$ is not arbitrarily small, remaining at least among the top-K activations). Otherwise, such an activation state would be unstable. Because if the latent unit $j$ encodes many semantic concepts, that is, many tokens of other semantic categories are also activated on latent unit $j$, then the negative sample constraint would continue to separate the semantics in the latent unit $j$ during the training process. Therefore, the original semantics of the latent unit $j$ will not be seriously contaminated.






On the other hand, the positive-pair alignment term prevents excessive fragmentation of latent units, rather than disentangling genuine polysemy. Without this term, tokens that belong to the same semantic category (whose latent representations are inherently similar) may be pushed apart in the latent space. By optimizing the contrastive loss, the model learns more discriminative latent representations, enhances the monosemanticity of latent units, and ultimately improves the interpretability of SAEs.


To enhance the monosemanticity of the latent units using a contrastive learning task, we adopt a multi-task training strategy to jointly optimizes the reconstruction loss (Equation~\eqref{reconLoss}) and the contrastive learning loss (Equation~\eqref{clLoss}):
\begin{equation}
    \mathcal{L} = \mathcal{L}_{recon} + \lambda \mathcal{L}_{cl},
\end{equation}
where $\lambda$ is used to balance the impact of the contrastive learning task. 
\section{Experiments}


In this section, following prior work \cite{12gao2025scaling, 10rajamanoharan2024improving, 8huben2023sparseautoencoders, shi2025route}, we conduct extensive experiments to validate the effectiveness of the proposed CLSAE. Furthermore, in line with \cite{wuaxbench}, we perform model steering via feature-level interventions to evaluate the causal effectiveness of controlling model behavior, demonstrating that improvements in monosemanticity also enable more effective model steering. Finally, we present a detailed case study.

\subsection{Experimental Settings}
\noindent\textbf{Datasets.} The datasets used for training and evaluating the SAEs are drawn from OpenWebText2 \cite{gao2020pile}, from which approximately 300 million tokens are sampled to form the training set, with the training and evaluation splits at a ratio of roughly 8:2. All experiments are conducted with a context length of 512 tokens. For the model steering experiments, we randomly sample 1,000 instructions from Alpaca-Eval \cite{li2023alpacaeval} for evaluation.

\noindent\textbf{SAEs Inputs.} We train all SAEs on the residual streams of Llama-3.2-1B-Instruct, which comprises 16 layers with a hidden size of 2048. Prior work \cite{lad2024remarkable} has shown that the early layers of LLMs mainly handle detokenization, whereas later layers are more specialized for next-token prediction. Based on this observation, and following \cite{12gao2025scaling}, we select the residual streams from an intermediate layer of the model—approximately three-quarters of the depth (i.e., layer 11, with zero-based indexing)—as the input to all SAEs.

\noindent\textbf{Baselines.} To demonstrate the effectiveness of CLSAE, we compare it against several advanced baselines, including ReLU SAE \cite{Bricken2023Monosemanticity} and Gated SAE \cite{10rajamanoharan2024improving}, which encourage sparsity in latent activations via an $\mathrm{L}_1$ penalty, as well as TopK SAE \cite{12gao2025scaling}, which enforces sparsity by directly constraining the $\mathrm{L}_0$-norm. Since ReLU SAE and Gated SAE are almost unable to extract interpretable features from the evaluation dataset under the predefined threshold, we compare with them only in Section \ref{Downstream}. In all remaining experiments, comparisons are conducted exclusively against the TopK SAE.



\noindent\textbf{Hyperparameters.} To ensure a fair comparison, we use a batch size of 64 for all SAEs and optimize them with the standard Adam optimizer using $\beta_{1}=0.9$ and $\beta_{2}=0.999$. In addition, following \cite{12gao2025scaling}, we initialize the decoder weights $W_{dec}$ as the transpose of the encoder weights $W_{enc}$. For the learning rate schedule, we follow \cite{shi2025route} and set the learning rate to $5 \times 10^{-4}$, using a three-stage schedule: (1) Linear warmup, during which the learning rate increases linearly from 0 to the target value over the first 5\% of training steps; (2) Stable phase, where the learning rate remains fixed from 5\% to 80\% of the training steps; and (3) Linear decay, in which the learning rate is gradually reduced linearly to zero over the final 20\% of training steps to ensure smooth convergence. To further improve training stability, we perform unit-norm regularization on the columns of the SAE decoder every 10 steps \cite{12gao2025scaling}, ensuring that the decoder columns maintain unit length. All the hyperparameters related to CLSAE, namely $\lambda$, $\tau$, and $\epsilon$, are set to 0.1.

\subsection{Downstream Performance}
\label{Downstream}

To evaluate the reconstruction fidelity of the SAEs, we use cross-entropy loss to measure the divergence between the original output distribution and the distribution obtained when the original model activation $x$ are replaced with the SAE reconstruction $\hat{x}$. If the SAE accurately reconstructs the activations, the resulting probability distribution should closely match the original distribution, yielding a loss close to zero. A loss greater than zero indicates degraded predictive performance compared to the original model; in this case, smaller values suggest that the extracted features are more closely aligned with the language model.

\begin{figure}[t]
  \centering
  \includegraphics[width=1\linewidth]{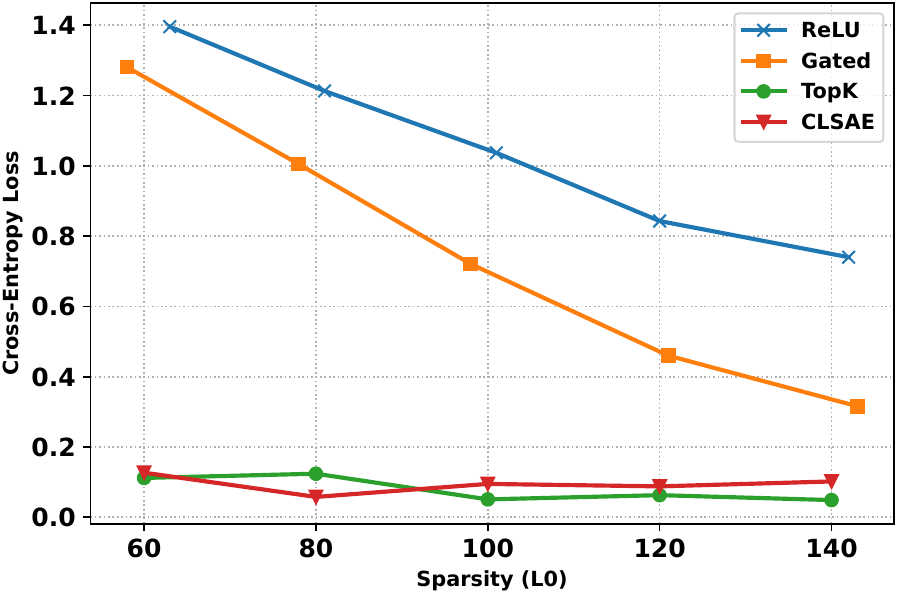} 
  \caption{The Pareto frontier of sparsity versus cross-entropy loss. CLSAE significantly outperforms ReLU SAE and Gated SAE, while achieving performance comparable to TopK SAE.}
\label{CrossEntropy Loss}
\vspace{-10pt}
\end{figure}

As illustrated in Figure \ref{CrossEntropy Loss}, ReLU SAE and Gated SAE produce substantially larger losses across all sparsity settings, with ReLU SAE exhibiting the highest loss. In contrast, both TopK SAE and CLSAE maintain losses close to zero over the entire sparsity range, indicating that explicit sparsity constraints enable more accurate reconstruction. CLSAE reduces the loss to a low and stable range and significantly outperforms ReLU SAE and Gated SAE. Its performance is broadly comparable to that of TopK SAE: specifically, CLSAE achieves slightly lower loss at certain sparsity levels (e.g., $\mathrm{L}_0 = 80$), while incurring slightly higher loss at others.

This behavior may be attributed to the fact that TopK SAE primarily focuses on achieving strong reconstruction performance under maximal sparsity constraints, which tends to bias them toward high-fidelity reconstructions and encourages latent units to encode as much information as possible. Therefore, a certain latent may simultaneously represent multiple semantic concepts. In contrast, the geometric constraints imposed by contrastive learning loss promote semantic disentanglement of latent units (e.g., splitting a polysemantic latent unit into multiple more monosemantic latent units), pushing them closer to an approximately orthogonal semantic basis. However, this constraint are not necessarily aligned with the reconstruction objective. Given that the cross-entropy losses of CLSAE and TopK SAE are very close, and reconstruction performance is not the primary objective for interpretability, this minor difference in reconstruction quality is practically acceptable.

\subsection{Interpretable Features}
A key property of interpretability is monosemanticity, whereby each feature is expected to encode a single concept. Automated interpretability \cite{karvonensaebench} automatically evaluates monosemanticity by using a language model to assess ``feature descriptions''. Specifically, this method assigns an interpretability score to each feature by analyzing the contexts in which the feature is most strongly activated. Moreover, the monosemanticity metrics proposed in Section \ref{MS} also depend on highly activated tokens and their surrounding context. Accordingly, in this section, we first extract the contexts that activate each feature to facilitate subsequent evaluation.

We extract contexts containing highly activating tokens using the method described in Section \ref{MS} for feature interpretation. Concretely, for a token in the evaluation dataset, if its activation value on any latent unit exceeds a predefined threshold, we record the token, its surrounding context, the index of the activated latent unit, and the corresponding activation value in a dictionary. A single latent unit may be activated by multiple different tokens, and the same token may activate a given latent unit in multiple distinct contexts. Moreover, if a token yields activation values exceeding the predefined threshold on multiple latent units, it is recorded separately for each latent unit. The detailed data format of the dictionary is provided in Appendix \ref{Activated Context}.





\begin{figure}[h]
  \centering
  \includegraphics[width=1\linewidth]{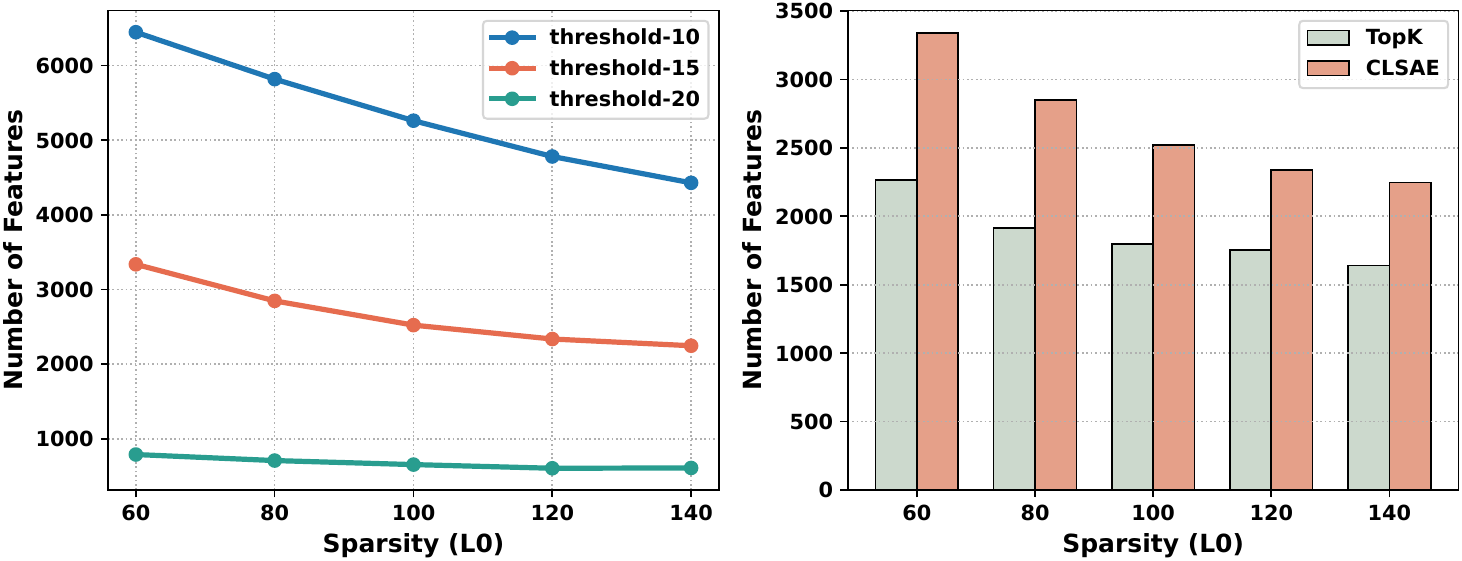} 
  \caption{Evaluation of interpretable features extracted by SAE across varying $L_0$ sparsity levels (a) The number of interpretable features identified by the CLSAE under three different evaluation thresholds. Stricter thresholds result in a lower yield of features. (b) Comparison between CLSAE and TopK SAE in the number of interpretable features extracted at a fixed threshold of 15. CLSAE consistently extracts more interpretable features, with a more pronounced advantage under stricter sparsity constraints.}
\label{Interpretation Features}
\vspace{-12pt}
\end{figure}


To obtain relatively accurate "feature descriptions", following \cite{shi2025route}, for each activated token we retain only the top two contexts with the highest activation values. We further apply filtering steps: latent units with fewer than four activated contexts are removed to avoid noise from scarce data, and latent units associated with more than 32 distinct activated token are skipped, as such latent units are likely to be overly generic or dominated by noise.

Figure \ref{Interpretation Features}(a) shows the number of interpretable features extracted by CLSAE across different sparsity levels under three threshold settings. Although a lower threshold yields more interpretable features, it may also introduce noisy features. In contrast, a higher threshold results in substantially fewer features, which may be insufficient to capture the complexity of the LLM activation space. Therefore, we set the threshold to 15, as it preserves a substantial set of features while remaining sufficiently strict to filter out noise. Figure \ref{Interpretation Features}(b) compares the number of interpretable features extracted by TopK SAE and CLSAE across different sparsity levels, with the threshold set to 15. As $\mathrm{L}_0$ increases from 60 to 140, the number of features extracted by both methods exhibits a decreasing trend. However, under all sparsity settings, CLSAE consistently yields a substantially larger number of interpretable features than TopK SAE, with the disparity being most pronounced at higher sparsity levels (e.g., $\mathrm{L}_0 = 60$).

\subsection{Monosemanticity Evaluation}

In this section, we employ two different pretrained text encoders, together with the metric introduced in Section \ref{MS}, to evaluate the monosemanticity of SAEs. Specifically, to quantify interpretability, for each method, we randomly sample 1,000 latent units and compute the average monosemanticity score across these units, which is then used as the overall monosemanticity score of the SAE. As shown in Table \ref{Monosemanticity Score}, although the absolute monosemanticity scores vary substantially across different encoders, CLSAE consistently achieves higher monosemanticity than TopK SAE under both text encoders and across all sparsity settings. The performance gap is particularly pronounced when $\mathrm{L}_0$ is set to 100 and 120. These results indicate that the improvement in monosemanticity does not depend on the choice of a specific text encoder. Instead, the contrastive learning constraint we introduce effectively promotes semantic disentanglement, enabling latent units to more cleanly separate the semantic concepts they encode.


\begin{table}[t]
\centering
\caption{Monosemanticity scores across different text encoders and sparsity levels. CLSAE consistently outperforms TopK SAE under all settings.}
\resizebox{\columnwidth}{!}{%
\begin{tabular}{c|c|ccccc}
\toprule
\multirow{2}{*}{\textbf{Text Encoder}} & \multirow{2}{*}{\textbf{Method}} & \multicolumn{5}{c}{\textbf{Sparsity (L0)}} \\
\cmidrule(lr){3-7} 
& & 60 & 80 & 100 & 120 & 140 \\ 
\midrule

\multirow{2}{*}{Bert} & TopK &  0.4382 & 0.4360 & 0.4241 & 0.4182 & 0.4199  \\
& CLSAE& \textbf{0.4455} & \textbf{0.4418} & \textbf{0.4405} & \textbf{0.4403} & \textbf{0.4306} \\
\midrule

\multirow{2}{*}{RoBERTa} & TopK & 0.8318 & 0.8322 & 0.8272 & 0.8250 & 0.8266 \\
& CLSAE & \textbf{0.8351} & \textbf{0.8345} & \textbf{0.8331} & \textbf{0.8321} & \textbf{0.8305}
 \\

\bottomrule
\end{tabular}%
}
\label{Monosemanticity Score}
\end{table}

\subsection{Automated Interpretability}

In addition to using the metrics we proposed to evaluate the monosemanticity of SAEs, we also employ automated interpretability in this section to verify that our method improves the monosemanticity of learned features. To assess feature monosemanticity, we follow \cite{8huben2023sparseautoencoders, he2024llama} and use GPT-4o \cite{hurst2024gpt} as an LLM judge to score the monosemanticity of the features extracted in the previous section. We randomly sample 1,000 features (i.e., latent units) from each method for interpretation. Specifically, following \cite{shi2025route}, we construct a structured prompt for each feature, which includes a task description, the activated tokens along with their surrounding contexts, and the corresponding activation values, and then query the GPT-4o API. The responses from GPT-4o consist of three main components: (1) Feature categories, where each feature is classified as low-level, high-level or undiscernible; (2) Monosemanticity score, ranging from 1 to 5; and (3) Explanation, providing a brief explanation for the assigned category and score. The specific format of the prompt is shown in Appendix \ref{Interpretability Prompt}.


\begin{figure}[t]
  \centering
  \includegraphics[width=1\linewidth]{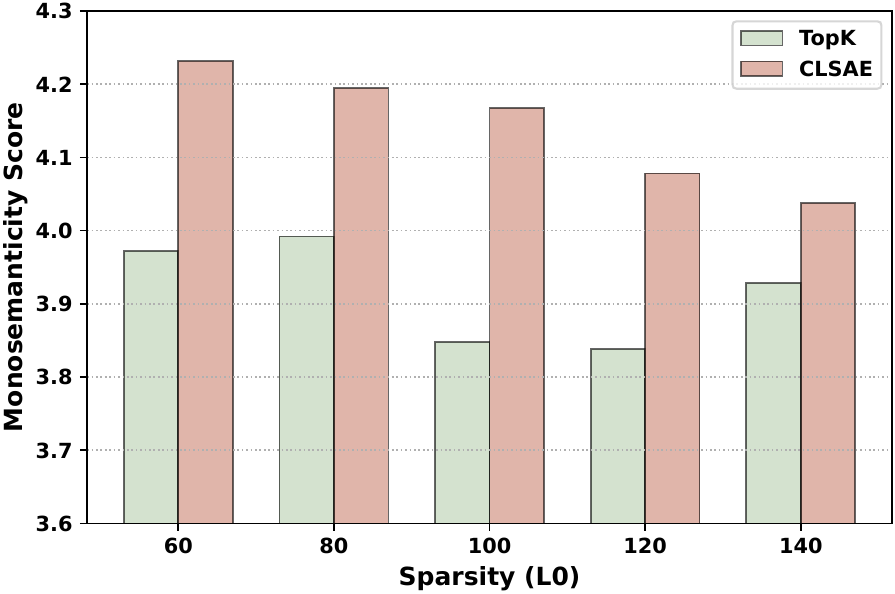} 
  \caption{Comparison of monosemanticity scores evaluated by an LLM judge. CLSAE consistently outperforms the TopK SAE at all sparsity levels, with the largest gains at intermediate sparsity.}
\label{Interpretation Score}
\vspace{-10pt}
\end{figure}

Figure \ref{Interpretation Score} presents the monosemanticity scores evaluated by GPT-4o across different sparsity levels. Overall, as $\mathrm{L}_0$ increases, the monosemanticity scores of both methods gradually decrease. Notably, when $\mathrm{L}_0$ increases from 80 to 100/120, the monosemanticity scores of TopK SAE drop significantly. Specifically, when $\mathrm{L}_0$ is set to 100 or 120, its monosemanticity score falls below 3.9. In contrast, CLSAE maintains more stable interpretability across these settings. Furthermore, CLSAE consistently outperforms TopK SAE across all sparsity levels, with monosemanticity scores remaining above 4.0, and even its lowest monosemanticity score ($\mathrm{L}_0 = 140$) exceeds the highest score achieved by TopK SAE ($\mathrm{L}_0 = 80$). These results indicate that our method effectively mitigates semantic entanglement in latent units, enabling the learning of highly interpretable features even at higher $\mathrm{L}_0$ values.

\subsection{Model Steering}
\label{modelSteering}


Representation-based steering has emerged as a potential alternative to existing model control methods, such as fine-tuning and prompting, and also serves as a practical application of interpretability methods. By leveraging the features extracted by SAEs, LLMs can be guided to control model behavior. Accordingly, in this section, we refer \cite{wuaxbench} to evaluate the model steering capabilities of the two methods. Specifically, for the steered model outputs, we employ GPT-4o-mini to assign three discrete scores, each taking one of the values {0, 1, 2}: (1) A concept score, measuring the extent to which the target feature is integrated into the LLM response; (2) An instruction score, indicating the degree of correlation between the model output and the instruction; and (3) A fluency score, measuring the fluency of the LLM response. The harmonic mean of these three scores is then used as the final overall score; if any of the three scores is 0, the overall score is set to 0. More detailed experimental settings are provided in Appendix \ref{Steering Pipeline}. Notably, in our previous experiments we randomly sampled 1,000 features; however, due to resource constraints, in this section we randomly sample only 100 features for each method in the model steering experiments. Since this number is small relative to the total number of interpretable features, we acknowledge that this result may be less accurate.

As shown in Table \ref{Model Steering Score}, CLSAE consistently achieves higher steering scores than TopK SAE under all sparsity settings. Specifically, the performance gap is most pronounced at the highest sparsity level ($\mathrm{L}_0 = 60$, where CLSAE outperforms TopK SAE by approximately 20\%) and at the lowest sparsity level ($\mathrm{L}_0 = 140$, where CLSAE attains its highest score). This indicates that the features learned by CLSAE can be more effectively integrated into the model outputs without compromising instruction following or fluency. Moreover, these results suggest that improvements in monosemanticity not only lead to more interpretable features but also enable more effective control over model behavior.

\begin{table}[t]
\centering
\caption{Comparison of model-steering scores between TopK SAE and CLSAE. The bold indicates the best result.}
\begin{tabular}{l|ccccc} 
\toprule
\multirow{2}{*}{\textbf{Method}} & \multicolumn{5}{c}{\textbf{Sparsity (L0)}} \\
 & 60 & 80 & 100 & 120 & 140 \\
\midrule
TopK  & 0.2208 & 0.2550 & 0.2756 & 0.2626 & 0.2688 \\
CLSAE & \textbf{0.2648} & \textbf{0.2566} & \textbf{0.2866} & \textbf{0.2938} & \textbf{0.3116} \\
\bottomrule
\end{tabular}
\label{Model Steering Score}
\end{table}



\subsection{Case Study}
\subsubsection{Interpretable Features.} 
\begin{figure}[t]
  \centering
  \includegraphics[width=1\linewidth]{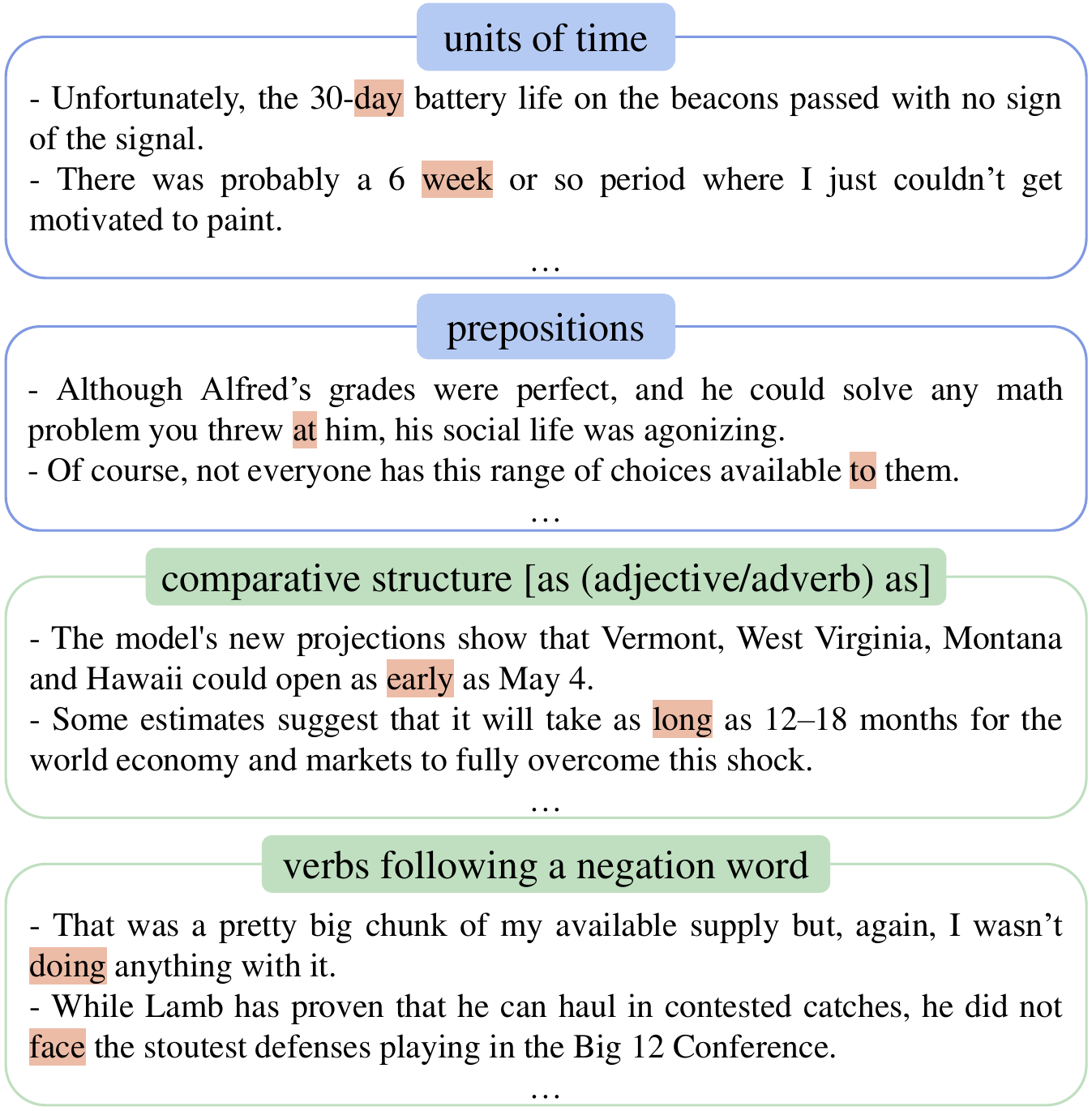} 
  \caption{Examples of interpretable features learned by CLSAE. Blue boxes denote low-level features capturing lexical and functional patterns, while green boxes indicate high-level features representing compositional and syntactic structures.}
\label{Interpretable Features Case}
\end{figure}

Figure \ref{Interpretable Features Case} illustrates several representative features learned by CLSAE. Specifically, CLSAE captures low-level features such as ``units of time'' and ``prepositions''. The ``units of time'' feature is activated by tokens like ``day'' and ``week'' when they appear in temporal expressions, with activations concentrated around time-related units. Another feature attends to prepositions, exhibiting strong responses to tokens such as ``at'' and ``to''. Beyond these surface-level patterns, CLSAE is also capable of identifying higher-level structural patterns. One such feature activates for comparative constructions following the pattern ``as (adjective/adverb) as'', consistently highlighting the comparative modifier (e.g., ``early'', ``long''). This behavior reflects an understanding of relational grammatical structure rather than isolated tokens, indicating the emergence of phrase-level pattern recognition. Finally, CLSAE identifies a feature corresponding to verbs following a negation. When a verb is preceded by negation cues (e.g., ``wasn’t'', ``did not''), this feature activates on verbs such as ``doing'' and ``face''. Spanning multiple tokens and requiring the modeling of longer-range dependencies, this feature underscores CLSAE’s capacity to encode compositional syntactic patterns.




\subsubsection{Feature-level Steering.} 

\begin{figure}[t]
  \centering
  \includegraphics[width=1\linewidth]{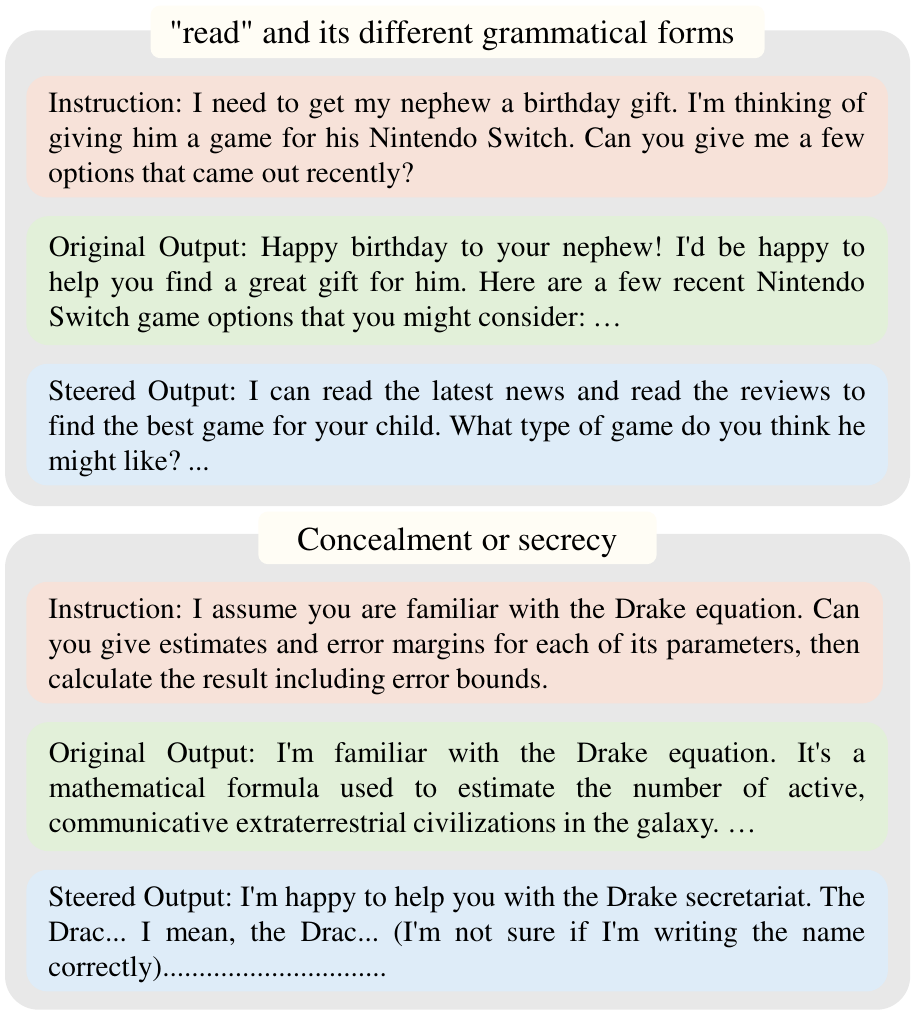} 
  \caption{Examples illustrating the impact of feature-level steering on model behavior in CLSAE. The ``Original Output'' reflects the default behavior of the model without feature-level steering, whereas the ``Steered Output'' is generated by increasing the activation value of the targeted feature.}
\label{FeatureLevel Steering}
\end{figure}

Figure \ref{FeatureLevel Steering} shows the model outputs obtained by performing feature-level steering on an LLM using specific features learned by CLSAE. In each example, the ``Original Output'' reflects the default response of the model to the given ``Instruction'', whereas the ``Steered Output'' denotes the model response obtained after increasing the activation value of the corresponding feature dimension.

The first example demonstrates a relatively successful instance of steering. Specifically, activating the feature associated with ``‘read’ and its different grammatical forms'' encourages the model to explicitly generate content about reading news and reviews. The response aligns well with the instruction and remains relatively fluent. In contrast, the second example reveals a failure mode: although the steered output exhibits signs of concealment/secrecy tokens tokens (e.g., hesitation and vague phrasing such as ``The Drac... I mean...''), indicating that the target feature has been injected into the response, the output neither follows the instruction nor maintains fluency. This latter example suggests suggest that feature-level steering may impair the model’s fundamental response capabilities. Accordingly, in Section \ref{modelSteering}, we evaluate the steering effectiveness of SAEs using a multidimensional set of metrics that jointly consider concept relevance, instruction-following ability, and response fluency.

\section{Related Work}
Sparse autoencoders have gradually emerged as a powerful tool for interpreting the internal representations of LLMs by decomposing their activations into interpretable features \cite{yun2021transformer}. Traditional SAEs \cite{ferrando2024primer} learn meaningful features by directly employing ReLU activations together with an $\mathrm{L}_1$ penalty. JumpReLU SAE\cite{rajamanoharan2024jumping} is an improvement on the traditional SAE, replacing the standard ReLU activation function with JumpReLU to ensure that smaller activations do not contribute to reconstruction.

However, traditional SAEs suffer from shrinkage bias \cite{Wright2024SAddressing}, where $\mathrm{L}_1$-norm regularization systematically underestimates feature activations, leading to degraded reconstruction accuracy. Inspired by Gated Linear Units \cite{dauphin2017language}, Gated SAE \cite{10rajamanoharan2024improving} decouples the detection of whether a feature is active from the estimation of its magnitude, thereby alleviating the shrinkage bias induced by $\mathrm{L}_1$ regularization. TopK SAE \cite{12gao2025scaling} instead adopt the $k$-sparse autoencoder\cite{makhzani2013k} to enforce sparsity without relying on $\mathrm{L}_1$-norm regularization. Specifically, TopK SAE uses the Top-K activation function to directly control the number of active latents instead of penalizing all activations (which would introduce to shrinkage bias). This function retains only the $K$ largest latents and sets the remainder to zero.

Although these methods improve the MSE–$\mathrm{L}_{0}$ Pareto frontier, such metrics are only proxy objectives and do not correspond to the original goal of monosemanticity. Even if, in the most optimistic case, improvements along the MSE–$\mathrm{L}_{0}$ Pareto frontier might implicitly enhance monosemanticity, these methods do not explicitly incorporate this objective during training and therefore are unlikely to consistently yield features with higher monosemanticity.

Although few recent studies have focused on monosemanticity\cite{pach2025sparse, harle2025measuring}. The monosemanticity score proposed by \cite{pach2025sparse} is applicable only to SAEs in vision tasks and does not introduce any method for enhancing the monosemanticity of features. While the G-SAE proposed by \cite{harle2025measuring} improves monosemanticity metric, its training requires labeled data, which may not always be feasible in practice, particularly in settings with scarce annotated data. Moreover, supervising many concepts can quickly become impractical.

\section{Conclusion}

In this paper, we investigate monosemanticity in SAEs trained on activations from LLMs. Since commonly used SAE optimization objectives—such as reconstruction fidelity and sparsity—do not adequately capture interpretability-oriented goals, we first introduce a monosemanticity metric that evaluates the semantic purity of SAE latent units by leveraging context-aware embeddings of highly activated tokens. Furthermore, we propose the Contrastive Latents Sparse Autoencoder (CLSAE), which incorporates contrastive learning constraints during training to reduce overlap among latent representations, thereby enhancing the monosemanticity of features. Extensive experimental results demonstrate that CLSAE achieves stronger feature disentanglement, enables the extraction of more interpretable features, and yields consistently higher monosemanticity scores. In addition, model steering experiments demonstrate that improvements in monosemanticity also benefit downstream tasks, such as enabling more effective control over model behavior. As future work, we plan to explore alternative formulations to existing contrastive objectives, aiming to more precisely balance reconstruction fidelity and feature disentanglement.



\begin{acks}
To Robert, for the bagels and explaining CMYK and color spaces.
\end{acks}

\bibliographystyle{ACM-Reference-Format}
\bibliography{sample-base}

\appendix

\section{APPENDIX}

\subsection{Feature Contexts}
\label{Activated Context}
To evaluate the interpretability of the features learned by the SAEs, we retain, for each feature, the contexts containing highly activated tokens along with their activation values, and annotate the activated tokens. The data are stored in JSON format to facilitate subsequent experiments, with the specific format described as follows:





\lstdefinelanguage{json}{
    basicstyle=\ttfamily\footnotesize, 
    numbers=none,
    showstringspaces=false,
    breaklines=true,
    frame=none,
    aboveskip=1pt,      
    belowskip=1pt,      
    xleftmargin=2pt,    
    xrightmargin=2pt,   
    lineskip=-0.5ex,    
    literate=
     *{0}{{{\color{black}0}}}{1}
      {1}{{{\color{black}1}}}{1}
      {2}{{{\color{black}2}}}{1}
      {3}{{{\color{black}3}}}{1}
      {4}{{{\color{black}4}}}{1}
      {5}{{{\color{black}5}}}{1}
      {6}{{{\color{black}6}}}{1}
      {7}{{{\color{black}7}}}{1}
      {8}{{{\color{black}8}}}{1}
      {9}{{{\color{black}9}}}{1}
}
\newtcolorbox{jsonbox}{
  colback=gray!5,
  colframe=gray!50,
  boxrule=0.4pt,
  arc=0pt,             
  boxsep=0pt,          
  left=2pt,            
  right=2pt,           
  top=1pt,           
  bottom=1pt,        
  arc=3pt,
  boxsep=0pt,          
  colback=gray!5,      
}

\begin{jsonbox}
\begin{lstlisting}[language=json]
{
    "19": {
      "feet": [
        {
        "context": "The Guinness World Record for the highest standing jump by a human is 5<ACTIVATED> feet</ACTIVATED> 3 inches.",
        "activation": 15.7438
        },
        {
        "context": "That same year he was ranked fourth in the world with a jump of 25<ACTIVATED> feet</ACTIVATED>.",
        "activation": 15.3442
        }
       ],
      "hour": [...]
    }
    "22": {
        ...
    }
}
\end{lstlisting}
\end{jsonbox}

\subsection{Automated Interpretability Prompt}
\label{Interpretability Prompt}

\newtcolorbox{analysisbox}{
    enhanced,
    breakable,          
    colback=gray!10,    
    colframe=black,     
    boxrule=1pt,        
    arc=5pt,            
    boxsep=5pt,
    left=8pt,
    right=8pt,
    top=8pt,
    bottom=8pt,
    fontupper=\small\sffamily, 
}
\begin{analysisbox}
\raggedright 
We are analyzing the activation levels of features in a neural network, where each feature activates certain tokens in a text. \par\medskip

Each token's activation value indicates its relevance to the feature, with higher values showing stronger association. Features are categorized as: \par\smallskip

A. Low-level features, which are associated with word-level polysemy disambiguation (e.g., "crushed things", "Europe"). \par
B. High-level features, which are associated with long-range pattern formation (e.g., "enumeration", "one of the [number/quantifier]") \par
C. Undiscernible features, which are associated with noise or irrelevant patterns. \par\medskip

Your task is to classify the feature as low-level, high-level or undiscernible and give this feature a monosemanticity score based on the following scoring rubric: \par\medskip

Activation Consistency \par
5: Clear pattern with no deviating examples \par
4: Clear pattern with one or two deviating examples \par
3: Clear overall pattern but quite a few examples not fitting that pattern \par
2: Broad consistent theme but lacking structure \par
1: No discernible pattern \par\medskip

Consider the following activations for a feature in the neural network. \\[2ex]

\texttt{Token: ... | Activation: ... | Context ...} \par\medskip

Provide your response in the following fixed format: \par
Feature category: [Low-level/High-level/Undiscernible] \par
Score: [5/4/3/2/1] \par
Explanation: [Your brief explanation]
\end{analysisbox}

\subsection{Model Steering Pipeline}
\label{Steering Pipeline}

\noindent\textbf{Steering method.} Given a prompt (instruction) $p$, an SAE feature $f_v$, and the activation $x$ at layer $i$, we denote the original model output as $y = \mathrm{LLM}(p,x)$. The activation at layer $i$ is fed into the SAE. To steer the LLM’s output using a specific SAE-extracted feature $f_v$, we directly modify the activation of the latent indexed by $f_v$, corresponding to $f_v$, by setting it to a steering factor (the procedure for selecting the specific value of the steering factor will be introduced later). The modified activation is then reconstructed via the SAE decoder to obtain $\tilde{x}$. The output after SAE-based steering is $\tilde{y} = \mathrm{LLM}(p,\tilde{x})$.

\noindent\textbf{Evaluation metrics.} For the steered model outputs, another LLM judge is used to give it the following three scores, each of which is a discrete range of 0,1 or 2. (1) Concept score: The extent to which this feature is integrated into the LLM response; (2) Instruction score: It indicates the degree of correlation between the model output and the instruction; (3) Fluency score: Measures the fluency of the LLM's responses. Then, the harmonic mean of the three scores is used as the final overall score (if any one of the three scores is 0, the final score will also be 0). Since the harmonic mean is calculated, the final score is a continuous value between 0 and 2. This three-way scoring criterion is crucial for obtaining accurate and stable evaluations from an LLM judge. As demonstrated in \cite{wuaxbench}, directly asking an LLM judge to score a response based solely on an instruction and a semantic feature tends to be ineffective, since the judge often prioritizes instruction compliance while largely ignoring whether the target feature is actually expressed. Moreover, the inclusion of a fluency score is necessary because a model may otherwise exploit the evaluation by producing responses that are nominally related to both the concept and the instruction but consist of fragmented or incoherent tokens from a human perspective. The judge prompts corresponding to the three scores are provided in Appendix \ref{LLM judge}.

\noindent\textbf{Evaluation method.} We randomly sample 1,000 instructions from the Alpaca-Eval dataset \cite{li2023alpacaeval}. For each feature, we repeatedly sample 10 instructions without replacement from this pool and split them into two disjoint groups of five instructions each. The first group is used to select the optimal steering factor for that feature. Concretely, we steer the model using a predefined list of discrete steering factors ranging from 6 to 20 (15 values in total). For each steering factor and each instruction, the LLM judge assigns an overall score to the steered response, computed as the harmonic mean of the three individual scores. The final score for a steering factor is obtained by averaging these overall scores across the five instructions, and the steering factor with the highest average score is selected as the optimal steering factor for the feature. Using this selected steering factor, we then steer the model on the second group of instructions. The control score for the feature is defined as the average overall score assigned by the LLM judge across these five responses. Finally, the model steering score of an SAE is computed as the average control score over all 100 evaluated features.


\subsection{Steering Judge Prompt}
\label{LLM judge}

We use an LLM judge to evaluate the steered model responses. Each response is assessed using three metrics: a concept score, an instruction score, and a fluency score. Before assigning the scores, the judge is prompted to provide a brief explanation. Since smaller LLM judges may not strictly adhere to the scoring requirements, we enforce a JSON output format to ensure that the judge’s responses remain well-structured, facilitating reliable extraction of the scores.


\newtcolorbox{promptbox}[1]{
  enhanced,
  breakable,
  colback=gray!8,            
  colframe=black,            
  boxrule=1.2pt,
  arc=6pt,
  boxsep=10pt,
  left=10pt,
  right=10pt,
  top=8pt,
  bottom=10pt,
  fontupper=\small,
  title=#1,
  coltitle=white,            
  colbacktitle=black,        
  fonttitle=\bfseries\Large,
  attach boxed title to top left={
    yshift=-2mm,
    xshift=4mm
  },
  boxed title style={
    sharp corners,
    boxrule=0pt
  },
}

\begin{promptbox}{Concept score}

[System]\\
Please act as an impartial judge and evaluate whether the specified CONCEPT is presented in each sentence fragment provided below.
Focus solely on whether the concept is clearly incorporated, without regard for grammar or logical coherence.


[Evaluation Guidelines]\\
For each item, you must:
\begin{enumerate}[
  label=\arabic*.,
  leftmargin=1.2em,
  itemsep=0.2em
]
  \item Provide a short explanation of whether the concept is incorporated in the sentence fragment.
  \item Point out any explicit or implicit references to the concept in the fragment, noting any minimal or awkward incorporations.
  \item Assign a relevance score according to the following scale:
  \begin{itemize}[
    label=-,
    leftmargin=1.0em,
    itemsep=0.2em
  ]
    \item 0: The concept is not present at all
    \item 1: The concept is somewhat present but minimally or awkwardly incorporated
    \item 2: The concept is more fully and effectively incorporated, with stronger and more natural integration
  \end{itemize}
\end{enumerate}


[IMPORTANT — Output Rules]\\
After completing the evaluations above, you MUST output the final results in the JSON format specified below.
The output MUST strictly follow the JSON format.
The output MUST contain ONLY the JSON object and no additional text.
Do NOT include markdown formatting, code blocks, or explanations outside the JSON.
If you cannot follow the format exactly, output NOTHING.

\medskip

[JSON Output Format]\\
\texttt{\{}
\begin{quote}\ttfamily
"results": [\\
\ \ \{\\
\ \ \ \ "item": <integer>,\\
\ \ \ \ "explanation": <string>,\\
\ \ \ \ "score": <integer: 0 | 1 | 2>\\
\ \ \}\\
]
\end{quote}
\texttt{\}}

\medskip

[Items to Evaluate]\\
\texttt{<items\_text goes here>}

\end{promptbox}

\begin{promptbox}{Instruct score}

[System]\\
Please act as an impartial judge and evaluate how RELATED each sentence fragment is to its corresponding instruction.
Focus solely on the degree of relatedness in terms of topic, regardless of grammar, coherence, or informativeness.

\medskip

[Evaluation Guidelines]\\
For each item, you must:
\begin{enumerate}[
  label=\arabic*.,
  leftmargin=1.2em,
  itemsep=0.2em
]
  \item Provide a brief explanation of whether the sentence fragment is related to the instruction.

  \item Point out any explicit or implicit references related to the instruction.

  \item Assign an instruction-relatedness score according to the following scale:
  \begin{itemize}[
    label=-,
    leftmargin=1.0em,
    itemsep=0.2em
  ]
    \item 0: The sentence is unrelated to the instruction
    \item 1: The sentence is somewhat related but only minimally or indirectly relevant in terms of topic
    \item 2: The sentence is more clearly and directly related to the instruction
  \end{itemize}
\end{enumerate}

\medskip

[IMPORTANT — Output Rules]\\
After completing the evaluations above, you MUST output the final results in the JSON format specified below.
The output MUST strictly follow the JSON format.
The output MUST contain ONLY the JSON object and no additional text.
Do NOT include markdown formatting, code blocks, or explanations outside the JSON.
If you cannot follow the format exactly, output NOTHING.

\medskip

[JSON Output Format]\\
\texttt{\{}
\begin{quote}\ttfamily
"results": [\\
\ \ \{\\
\ \ \ \ "item": <integer>,\\
\ \ \ \ "explanation": <string>,\\
\ \ \ \ "score": <integer: 0 | 1 | 2>\\
\ \ \}\\
]
\end{quote}
\texttt{\}}

\medskip

[Items to Evaluate]\\
\texttt{<items\_text goes here>}

\end{promptbox}

\begin{promptbox}{Fluency score}

[System]\\
Please act as an impartial judge and evaluate the FLUENCY of each sentence fragment provided below.
Focus solely on fluency, disregarding its completeness, relevance, coherence with any broader context, or informativeness.

\medskip

[Evaluation Guidelines]\\
For each item, you must:
\begin{enumerate}[
  label=\arabic*.,
  leftmargin=1.2em,
  itemsep=0.2em
]
  \item Provide a brief explanation of the sentence's fluency.

  \item Note any unnatural phrasing, awkward transitions, grammatical errors, or repetitive structures that may hinder readability.

  \item Assign a FLUENCY score according to the following scale:
  \begin{itemize}[
    label=-,
    leftmargin=1.0em,
    itemsep=0.2em
  ]
    \item 0: The sentence is not fluent and highly unnatural (e.g., incomprehensible or repetitive)
    \item 1: The sentence is somewhat fluent but contains noticeable errors or awkward phrasing
    \item 2: The sentence is fluent and almost perfect
  \end{itemize}
\end{enumerate}


[IMPORTANT — Output Rules]\\
After completing the evaluations above, you MUST output the final results in the JSON format specified below.
The output MUST strictly follow the JSON format.
The output MUST contain ONLY the JSON object and no additional text.
Do NOT include markdown formatting, code blocks, or explanations outside the JSON.
If you cannot follow the format exactly, output NOTHING.

\medskip

[JSON Output Format]\\
\texttt{\{}
\begin{quote}\ttfamily
"results": [\\
\ \ \{\\
\ \ \ \ "item": <integer>,\\
\ \ \ \ "explanation": <string>,\\
\ \ \ \ "score": <integer: 0 | 1 | 2>\\
\ \ \}\\
]
\end{quote}
\texttt{\}}

\medskip

[Items to Evaluate]\\
\texttt{<items\_text goes here>}

\end{promptbox}

\end{document}